\pdfoutput=1
\documentclass[conference]{IEEEtran}
\usepackage{times}

\usepackage[numbers]{natbib}
\usepackage{multicol}
\usepackage[bookmarks=true]{hyperref}
\usepackage{graphicx}
\usepackage{amsmath}
\usepackage{booktabs}
\usepackage{xcolor}

\newcommand{\figcapskip}{\vspace{-0.5\baselineskip}}

\hypersetup{
   pdfauthor={Takuya Hiraoka, Gang Yan, Yang Chen, Motoki Omura, Hideyuki Ichiwara, Shuhei Watanabe, Hirokazu Ishida},
   pdftitle={How Smooth Can Real-Time Action Chunking Be? Success-Smoothness Trade-offs of Inference-Time Guidance},
   pdfsubject={Robotics},
   pdfkeywords={Action chunking, Real-time chunking, Flow policies, Smoothness}
}

\begin{document}

\title{How Smooth Can Real-Time Action Chunking Be?\\Success--Smoothness Trade-offs of Inference-Time Guidance}

\author{\IEEEauthorblockN{Takuya Hiraoka, Gang Yan, Yang Chen, Motoki Omura, Hideyuki Ichiwara, Shuhei Watanabe, Hirokazu Ishida}
\IEEEauthorblockA{SB Intuitions Corp.}}

\maketitle

\begin{abstract}
Asynchronous execution of action chunks causes discontinuities at chunk boundaries, and inference-time guidance such as real-time chunking (RTC) reduces them without retraining.
Guidance methods aim at both smooth motion and task success, yet they have mostly been tuned for success, and their success--smoothness trade-offs have not been compared.
We tune the hyperparameters of four guidance methods for success and smoothness jointly and compare their Pareto fronts in the Kinetix simulation benchmark and on a real-robot task.
We find that RTC cannot be tuned to be as smooth as the three methods that do not use its Jacobian term (Jacobian-free methods).
We show that the Jacobian causes this by shrinking RTC's correction toward the previous chunk in directions where the policy is confident.
Moreover, once smoothness is constrained, the recent Jacobian-free method (FreeBar) does no better than simpler ones.
Comparing guidance methods by success alone can thus hide how they differ in smoothness.
We encourage the community to take the success--smoothness trade-off into account when developing and evaluating these methods.
\end{abstract}

\IEEEpeerreviewmaketitle

\section{Introduction}
\label{sec:intro}

Asynchronous execution of action chunks makes the robot's motion discontinuous at chunk boundaries.
Modern policies, including vision-language-action models (VLAs) such as $\pi_0$~\citep{pi0}, $\pi_{0.5}$~\citep{pi05}, and GR00T N1~\citep{gr00tn1}, generate a chunk of future actions at each inference step.
To hide the inference latency, the robot keeps executing the current chunk while the next one is inferred~\citep{rtc}.
Because the new chunk is inferred from a newer observation, it can disagree with the actions it replaces, which appears as a jump at the chunk boundary.

Inference-time guidance methods have been proposed to correct these boundaries without retraining.
They steer each new chunk toward the actions already committed to execution.
For example, RTC~\citep{rtc} inpaints the new chunk using guidance through the policy Jacobian.
Other methods guide without this Jacobian (Jacobian-free methods): FluxVLA~\citep{fluxvla} drops it from RTC's guidance (RTC w/o Jacobian), and FreeBar~\citep{freebar} also guides without it.
Guidance methods aim to make the motion smooth at chunk boundaries and to improve task success.

However, although these methods aim at smoothness, they have mostly been tuned for task success~\citep{rtc,freebar}, and their success--smoothness trade-offs have not been compared.
Smoothness matters on a real robot because jerky commands excite vibrations and are hard for the controller to track~\citep{piazzi2000minjerk}.
Jerky motion can also seriously damage the robot and objects around it, and it gives people a bad impression of the robot, which hinders its acceptance.
In practice, a method should therefore be chosen by balancing task success against smoothness, not by task success alone.

We compare the success--smoothness trade-off of four guidance methods: RTC, the two existing Jacobian-free methods (RTC w/o Jacobian and FreeBar), and convex blending, a simple Jacobian-free baseline we add.
Our hypothesis is that \textit{comparison by success alone hides how these methods differ: RTC's Jacobian term limits how smooth RTC can be, and the Jacobian-free methods pay for smoothness with success or completion time}.
To test it, we tune the hyperparameters of each method for success and smoothness jointly and compare their Pareto fronts in the Kinetix simulation benchmark~\citep{kinetix} and on a real-robot task.
We make three contributions:
\begin{itemize}
\item We propose a tuning framework for representative inference-time guidance methods, which expresses their guidance-specific hyperparameters with shared position weights and a per-step strength (Section~\ref{sec:method}).
\item We find that tuning RTC's hyperparameters cannot make RTC as smooth as the Jacobian-free methods, both in Kinetix and on the real-robot task.
In Kinetix, tuning lowered RTC's jerk by only 1.2\% at most, and we explain this floor with the spectrum of RTC's Jacobian (Section~\ref{sec:kinetix}).
On the real robot, no tuned RTC setting met the jerk cap we set for safe deployment, whereas all three Jacobian-free methods met it (Section~\ref{sec:robot}).
\item We find that, once smoothness is constrained, the recent Jacobian-free method (FreeBar) does no better than the two simpler ones.
In Kinetix, its Pareto front nearly coincides with that of RTC w/o Jacobian, and only convex blending goes below their lowest jerk ratio (Fig.~\ref{fig:kinetix}).
On the robot, FreeBar showed no advantage over the other two (Section~\ref{sec:robot}).
\end{itemize}

\begin{figure*}[t]
   \centering
   \includegraphics[width=\textwidth]{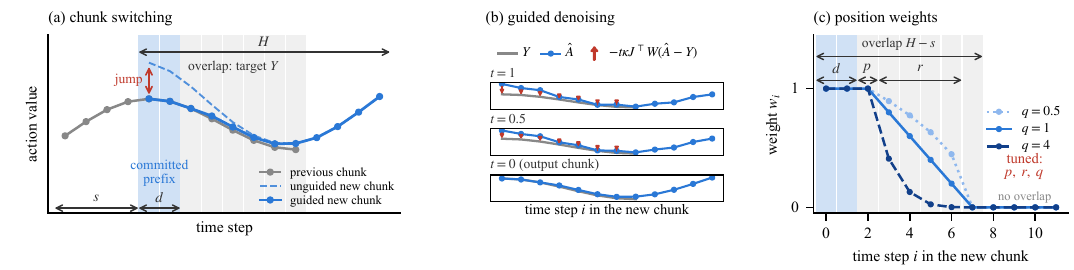}
   \figcapskip
   \caption{Guidance and its tuning. (a) Timeline of the previous and new chunks with chunk length $H$, delay $d$, execution horizon $s$, the committed prefix (blue), and the rest of the overlap (grey). (b) Denoising steps of the same new chunk from flow time $t=1$ to the output chunk at $t=0$. Guidance pulls the clean-chunk estimate $\hat{A}$ toward the overlapping actions $Y$ of the previous chunk, in proportion to $w_i$. (c) Position weights $w_i$ over the new chunk, and what tuning changes: frozen length $p$, decay range $r$, and decay power $q$. Weights are 0 outside the overlap of $H-s$ actions.}
   \label{fig:concept}
   \end{figure*}

\section{Related Work}
\label{sec:related}

\textbf{Inference-time guidance methods for real-time action chunking.}
Inference-time methods steer a pretrained flow or diffusion policy toward the committed actions~\citep{rtc,potr,fluxvla,freebar}.
Each method fixed its hyperparameters after a small sweep, and RTC and FreeBar judged the sweep by task success~\citep{rtc,freebar}.
SEAM and POTR report both success and jerk, but they sweep only a few hyperparameters of their own method~\citep{potr,seam}.
In contrast, we tune four guidance methods for success and smoothness jointly and compare their Pareto fronts.

\textbf{Action-space smoothing and control.}
Temporal ensembling (TE)~\citep{act} averages overlapping chunks in action space, acting like a low-pass filter~\citep{casiez2012oneeuro} that adds lag without resolving chunk disagreement; consistent with~\citep{rtc}, we observe TE oscillating on our robot even at about 73\,ms latency (Section~\ref{sec:robot}).
Classical model predictive control penalizes input changes between plans~\citep{rawlings2017mpc}, but requires a dynamics model unavailable in flow policies.

\textbf{Training-time methods.}
Training-time methods retrain the policy~\citep{ttrtc,softrtc,legato,vlash} or train an additional correction head~\citep{a2c2} to handle the inference delay.
A comparative study~\citep{chunkcompare} evaluates inference-time RTC~\citep{rtc} and training-time methods~\citep{ttrtc,a2c2,vlash}.
We focus on inference-time methods, which keep a pretrained policy unchanged.

\section{Inference-Time Guidance and Its Tuning}
\label{sec:method}

\textbf{Preliminaries: flow policy under inference delay.}
We assume that action chunks are generated by a flow-matching policy~\citep{flowmatching}, as is common in recent VLAs~\citep{pi0,gr00tn1,pi05}.
The policy generates a chunk of $H$ actions, $A = [a_0, \dots, a_{H-1}]$ ($i$ in $a_i$ is the time step), by integrating a learned velocity $v(x_t, o, t)$, conditioned on the observation $o$ (e.g., camera images and robot state), in a fixed number of denoising steps.
The noisy chunk $x_t$ runs from Gaussian noise at flow time $t=1$ to the output chunk at $t=0$.
At each step, the policy's estimate of the clean chunk is $\hat{A} = x_t - t\,v$.
The robot executes $s$ actions of each chunk (execution horizon $s$) before the next chunk starts.
The new chunk thus overlaps the last $H-s$ actions of the previous chunk, and we denote these actions by $Y$, aligned with time steps $0$ to $H-s-1$ of the new chunk (Fig.~\ref{fig:concept}a).
With inference delay $d$, the first $d$ actions of $Y$ are already committed to execution (committed prefix).
Guidance pulls $\hat{A}$ toward $Y$, with full weight on the committed prefix and smaller weights after it (Fig.~\ref{fig:concept}b).

\textbf{Shared form of guidance.}
All guidance methods we study share one form.
These methods shift the policy velocity along a position-weighted error $W(\hat{A} - Y)$ by a scalar $\kappa$ (Fig.~\ref{fig:concept}b).
The methods differ only in how $\kappa$ is chosen and whether the policy Jacobian is used.
The guided velocity is
\begin{equation}
\tilde{v} = v + \kappa\, J^{\top} W (\hat{A} - Y),
\label{eq:shared}
\end{equation}
where chunks are treated as vectors and $W$ is a diagonal matrix that applies a position weight $w_i \in [0,1]$ to all dimensions of $a_i$, with $w_i=0$ for $i \ge H-s$, where $Y$ has no action and is padded with zeros.
RTC~\citep{rtc} uses $J=\partial \hat{A}/\partial x_t$.
RTC w/o Jacobian~\citep{fluxvla} and the other methods use $J=I$.
For a policy whose estimate $\hat{A}$ is the posterior mean, $J = \frac{1-t}{t^2}\,\mathrm{Cov}[A \mid x_t, o]$ (second-order Tweedie identity~\citep{boys2023tmpd,meng2021highorder}), so RTC scales the correction in each direction by how uncertain the policy is there.
Table~\ref{tab:methods} lists $\kappa$.
RTC~\citep{rtc} and RTC w/o Jacobian~\citep{fluxvla} clip RTC's time-dependent guidance weight $c(t) = (t^2+(1-t)^2)/(t(1-t))$ at $\beta$.
FreeBar~\citep{freebar} computes $\kappa$ from a barrier condition on the current error.
To see how far the simplest member of this form can go, we add convex blending to the comparison.
Convex blending uses $\kappa = g(t)/t$ with a gate $g(t) = \min(\beta, c(t))/\beta$, RTC's clipped weight rescaled to $[0,1]$.
With this $\kappa$, the guided clean estimate $x_t - t\tilde{v}$ is $(I - g(t)W)\hat{A} + g(t)WY$, a convex combination of the policy's prediction and $Y$.
RTC w/o Jacobian gives $(I - t\kappa W)\hat{A} + t\kappa WY$, which overshoots $Y$ where $t\kappa w_i > 1$ (e.g., on the committed prefix for $t > 1/2$ at $\beta=5$), so convex blending removes this overshoot as well as the Jacobian.

\begin{table}[t]
\centering
\caption{The compared methods in the shared form~\eqref{eq:shared}.}
\label{tab:methods}
\footnotesize
\setlength{\tabcolsep}{3pt}
\begin{tabular}{@{}llc@{}}
\toprule
Method & $\kappa$ & Uses $J$? \\
\midrule
RTC~\citep{rtc} & $\min(\beta, c(t))$ & yes \\
RTC w/o Jacobian~\citep{fluxvla} & $\min(\beta, c(t))$ & no \\
FreeBar~\citep{freebar} & state-dependent barrier ($\alpha$), capped at $\beta$ & no \\
Convex blending & $g(t)/t$ (schedule only) & no \\
\bottomrule
\end{tabular}
\end{table}

\begin{table*}[t]
   \centering
   \caption{Kinetix: best mean success under a cap on the jerk ratio (jerk relative to untuned RTC). ``No cap'' allows a jerk ratio above 1, and -- means that no point meets the cap. Values are mean success $\pm$ 95\% CI half-width. Bold marks the best in each row.}
   \label{tab:kinetix}
   \small
   \resizebox{\ifdim\width>\textwidth\textwidth\else\width\fi}{!}{%
   \begin{tabular}{@{}c|c|c|c|c|ccc|c|cc@{}}
   \toprule
    & RTC & RTC & RTC w/o Jac. & FreeBar & \multicolumn{3}{c|}{Convex blending} & TE & RTC w/o Jac. & FreeBar \\
   $d$ & untuned & $\le$1.0 & $\le$1.0 & $\le$1.0 & $\le$1.0 & $\le$0.8 & $\le$0.6 & $\le$1.0 & no cap & no cap \\
   \midrule
   0 & 0.918{\scriptsize$\pm$0.003} & \textbf{0.920{\scriptsize$\pm$0.003}} & 0.909{\scriptsize$\pm$0.003} & 0.912{\scriptsize$\pm$0.003} & 0.911{\scriptsize$\pm$0.003} & 0.897{\scriptsize$\pm$0.003} & 0.873{\scriptsize$\pm$0.004} & 0.905{\scriptsize$\pm$0.003} & 0.915{\scriptsize$\pm$0.003} & 0.913{\scriptsize$\pm$0.003} \\
   1 & 0.891{\scriptsize$\pm$0.004} & \textbf{0.895{\scriptsize$\pm$0.004}} & 0.878{\scriptsize$\pm$0.004} & 0.874{\scriptsize$\pm$0.004} & 0.830{\scriptsize$\pm$0.004} & 0.820{\scriptsize$\pm$0.004} & 0.813{\scriptsize$\pm$0.004} & 0.767{\scriptsize$\pm$0.004} & 0.887{\scriptsize$\pm$0.004} & 0.885{\scriptsize$\pm$0.004} \\
   2 & 0.843{\scriptsize$\pm$0.004} & 0.846{\scriptsize$\pm$0.004} & 0.802{\scriptsize$\pm$0.004} & 0.806{\scriptsize$\pm$0.004} & 0.784{\scriptsize$\pm$0.005} & 0.763{\scriptsize$\pm$0.004} & 0.727{\scriptsize$\pm$0.004} & 0.712{\scriptsize$\pm$0.005} & 0.842{\scriptsize$\pm$0.004} & \textbf{0.849{\scriptsize$\pm$0.004}} \\
   3 & 0.744{\scriptsize$\pm$0.005} & 0.745{\scriptsize$\pm$0.005} & 0.734{\scriptsize$\pm$0.005} & 0.718{\scriptsize$\pm$0.005} & 0.697{\scriptsize$\pm$0.005} & 0.650{\scriptsize$\pm$0.005} & -- & 0.592{\scriptsize$\pm$0.005} & 0.779{\scriptsize$\pm$0.005} & \textbf{0.795{\scriptsize$\pm$0.004}} \\
   \bottomrule
   \end{tabular}}
   \end{table*}

\textbf{Tuning framework.}
We express each method's guidance-specific hyperparameters with position weights (frozen length $p$, decay range $r$, decay power $q$; Fig.~\ref{fig:concept}c) and the parameters of the per-step strength $\kappa$ ($\beta$ and FreeBar's barrier parameter $\alpha$).
The weight is $w_i=1$ for the $d$ positions of the committed prefix and the next $p$ positions (frozen length).
On the next $r$ positions (decay range), $w_i = u_i^{q}$, where $u_i = 1-(i-d-p+1)/(r+1)$ falls linearly from $r/(r+1)$ to $1/(r+1)$.
If the decay range would pass the end of the overlap, we shorten $r$ to end there.
All later positions get $w_i=0$.
We optimize these hyperparameters with respect to success and smoothness using MOTPE~\citep{motpe2020,motpe2022} in Optuna~\citep{optuna}.
The Pareto front for each method is approximated by the set of non-dominated trials.
We keep $H$, $s$, the number of trials, and the number of denoising steps fixed across methods.

\textbf{Smoothness metric.}
We measure smoothness by the mean jerk of the executed action sequence $a_1, \dots, a_T$,
\begin{equation}
\bar{J} = \frac{1}{T-3}\sum_{k=1}^{T-3} \bigl\|a_{k+3} - 3a_{k+2} + 3a_{k+1} - a_k\bigr\|^2,
\label{eq:jerk}
\end{equation}
the squared third difference summed over action dimensions and averaged over time.
A jump or an abrupt change of direction at a chunk boundary makes the third difference large, so this jerk captures the discontinuity that guidance aims to remove.
Because the scale of jerk differs across tasks, we report the \textit{jerk ratio}, the jerk relative to a reference on the same task: untuned RTC in Kinetix (Section~\ref{sec:kinetix}), and on the robot task, the unguided policy in offline tuning and one of the deployed settings in the robot runs (Section~\ref{sec:robot}).

We apply our tuning framework in Kinetix, where success and smoothness are measured in closed loop (Section~\ref{sec:kinetix}), and on a real robot, where the methods are tuned offline on recorded data and the selected points are deployed (Section~\ref{sec:robot}).

\section{Simulation Experiments: Kinetix}
\label{sec:kinetix}

\textbf{Compared methods.}
In this section, we tune the four guidance methods of Section~\ref{sec:method} in Kinetix and compare them.
We also include TE~\citep{act}, which is widely used with action chunking, as a reference.
The official RTC Kinetix code~\citep{rtc} has no TE, so we implement it as $(I-W)A+WY$ after denoising, where $A$ is the unguided chunk.
We do not tune TE but give it the weights $W$ of each Pareto point of convex blending.
With the gate of convex blending fixed at $g=1$, TE then differs from convex blending only in blending after denoising instead of during it.

\textbf{Tasks and policies.}
Kinetix~\citep{kinetix} is a suite of 2D physics-based control tasks. %
We use 12 levels and the flow policies of the official RTC Kinetix code, and we evaluate them in closed loop with simulated delay $d$.
The policies use $H=8$, $s=\max(d,1)$, and 5 denoising steps.

\textbf{Tuning.}
We tune each method at $d=2$ for two objectives, the mean success over levels and the jerk ratio.
Here the jerk ratio is the geometric mean over levels of each level's closed-loop jerk relative to untuned RTC, which is RTC at the RTC paper's setting.
As the RTC paper uses one setting for all levels~\citep{rtc}, each method's setting is shared by all levels.
Each method's search runs 502 trials, and each trial evaluates 1024 rollouts per level.
We search frozen length in $[0, H-s-d]$, decay range in $[1, H-s-d]$, decay power in $[0.3, 16]$, $\beta$ in $[1, 50]$, and FreeBar's barrier parameter $\alpha$ in $[1, 100]$.

\begin{figure}[t]
   \centering
   \includegraphics[width=\columnwidth]{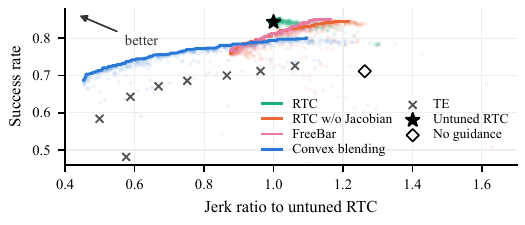}
   \figcapskip
   \caption{Kinetix Pareto fronts at $d=2$: mean success over 12 levels in the tuning trials against the jerk ratio. The star marks untuned RTC, and crosses mark TE with the weights of convex blending's Pareto front. The diamond marks the policy without guidance. Upper left is better.}
   \label{fig:kinetix}
   \end{figure}

\textbf{Re-evaluation.}
We re-evaluate up to eight points spread along each method's Pareto front with a new seed and 2048 rollouts per level at $d=0$--$3$, because picking the best of many noisy trials can overrate the Pareto fronts.
At each $d$, Table~\ref{tab:kinetix} reports the best of these points whose jerk ratio, relative to untuned RTC at the same $d$, meets a cap.
At $d=2$, the success of each point changed by at most 0.005, so the Pareto fronts are not artifacts of evaluation noise.
On re-evaluation, the policy without guidance has a success of 0.711 at a jerk ratio of 1.26 (Fig.~\ref{fig:kinetix}), so guidance improves both objectives.

\textbf{Finding 1: tuning cannot make RTC as smooth as the Jacobian-free methods.}
In the tuning trials, RTC's jerk ratio stays near 1, whereas the Jacobian-free methods reach much lower jerk ratios (Fig.~\ref{fig:kinetix}).
All 502 RTC trials have a jerk ratio of at least 0.988.
In contrast, the lowest jerk ratio is 0.88 for RTC w/o Jacobian and FreeBar and 0.45 for convex blending.
RTC w/o Jacobian shares RTC's $\kappa$ and search ranges, so we attribute RTC's higher minimum jerk to the Jacobian term.

\begin{figure}[t]
\centering
\includegraphics[width=\columnwidth]{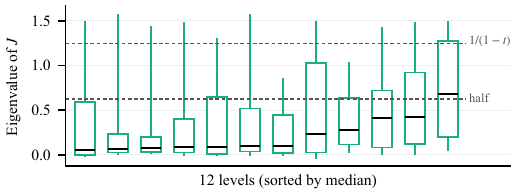}
\figcapskip
\caption{Spectrum of RTC's Jacobian $J$ in Kinetix (untuned RTC, $d=2$, 16 episodes per level): eigenvalues of $(J+J^{\top})/2$ at the last denoising step ($t=0.2$), per level. Boxes span the 25th--75th percentiles, whiskers the 5th--95th, and bars mark the median. Dashed lines mark the maximum $1/(1-t)=1.25$ for an ideal policy with a log-concave action distribution and half of it. Most eigenvalues lie below half of the maximum, so RTC shrinks the correction in most directions. Eigenvalues above 1.25 can arise from multimodal action distributions or from errors of the trained policy.}
\label{fig:spectrum}
\end{figure}

\textbf{Why the Jacobian limits smoothness.}
RTC's Jacobian shrinks the correction in directions where the policy is confident, and tuning cannot undo this shrinkage.
For an ideal policy, $J$ is proportional to the posterior covariance (Section~\ref{sec:method}), so it scales the correction in each eigendirection by an eigenvalue from 0 (confident) up to $1/(1-t)$ (uncertain) when the action distribution is log-concave.
We computed $J$ of untuned RTC on the observations of 16 recorded episodes per level.
At the last denoising step ($t=0.2$), half to seven eighths of the eigenvalues in each level lie below half of this maximum (Fig.~\ref{fig:spectrum}).
Accordingly, 68--100\% of RTC's final weighted residual $\|W(A-Y)\|^2$ lies in these confident directions, and this residual is 3.3--6.0 times that of RTC w/o Jacobian.
The gain that tuning controls is bounded: the weights are at most 1, and $\kappa=\min(\beta, c(t))$ is at most 4.25 at every step except the first ($t=1$).
At the first step, $J$ is nearly zero (4\% of its norm at the last step), so a large $\kappa$ has little effect there.
A $\kappa$ above $c(t)$ would not help either.
Along an eigendirection of $J$ with eigenvalue $\lambda$, a guided step removes the fraction $t\kappa\lambda$ of the error $\hat{A}-Y$ (where $w_i=1$).
With $\kappa=c(t)$, this fraction is already above 1 in the most uncertain directions ($\lambda=1/(1-t)$).
Since $\kappa$ scales all directions alike, raising it would overshoot $Y$ there, even at the last step.

\textbf{Finding 2: Jacobian-free methods trade success for smoothness.}
At the smoothness of untuned RTC, RTC has the highest success, and the Jacobian-free methods lose success as they become smoother (Fig.~\ref{fig:kinetix}).
In the tuning trials under a jerk-ratio cap of 1.0 at $d=2$, RTC's best success is 0.849, close to untuned RTC (0.843) and above every Jacobian-free method (at most 0.812).
RTC w/o Jacobian shares RTC's $\kappa$, so RTC's higher success at this cap also comes from the Jacobian term.
As the cap tightens from 1.0 to 0.6, convex blending's best success falls from 0.794 to 0.742.
The three Jacobian-free methods nearly share one Pareto front where their ranges overlap: under a cap of 0.9, their best success lies within 0.781--0.784.
Up to a jerk-ratio cap of 1.05, FreeBar's best success stays within 0.004 of that of RTC w/o Jacobian, so its state-dependent $\kappa$ brings no gain once smoothness is constrained.

\textbf{Effect of delay.}
The success cost of avoiding the Jacobian term depends on the delay (Table~\ref{tab:kinetix}).
At $d=0$, every method except TE stays within 0.01 of untuned RTC under a jerk-ratio cap of 1.0.
At $d=1$--$3$, tuned RTC leads every Jacobian-free method under this cap.
Without the cap, however, RTC w/o Jacobian and FreeBar exceed tuned RTC at $d=3$, at jerk ratios of 1.05--1.10.

\section{Real-Robot Experiments with Offline Tuning}
\label{sec:robot}

We test whether the two findings of Section~\ref{sec:kinetix} hold on a real-robot task.
Tuning on a robot is costly and unsafe, so we tune offline on recorded data and deploy selected points.

\begin{figure}[t]
   \centering
   \resizebox{\columnwidth}{!}{%
   \includegraphics[height=3cm]{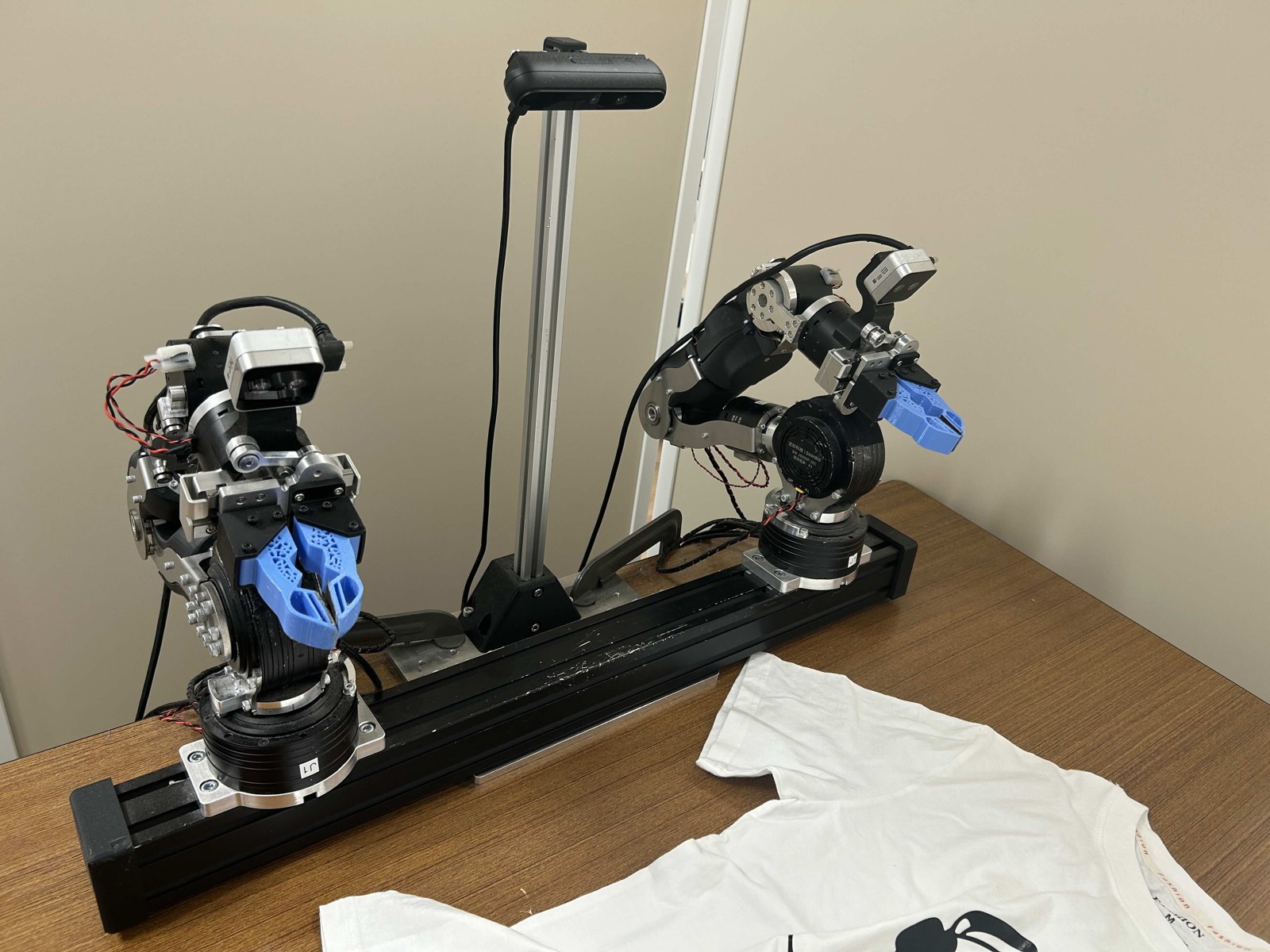}\hspace{1mm}%
   \includegraphics[height=3cm]{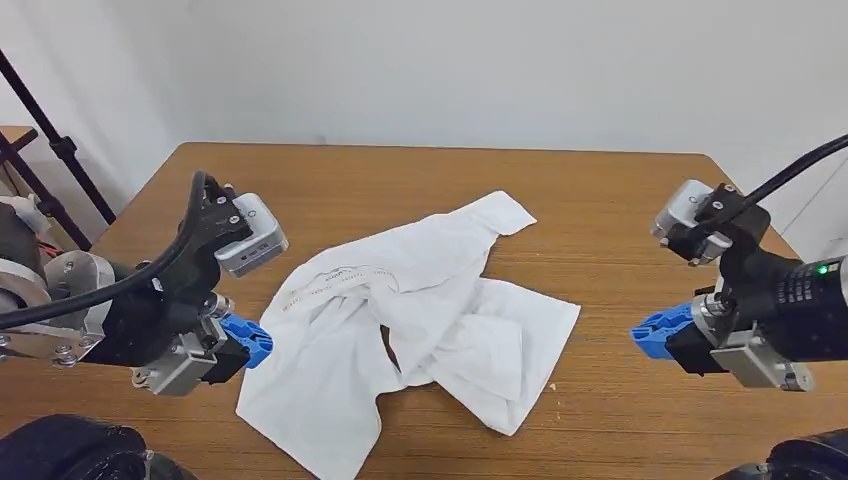}\hspace{1mm}%
   \includegraphics[height=3cm]{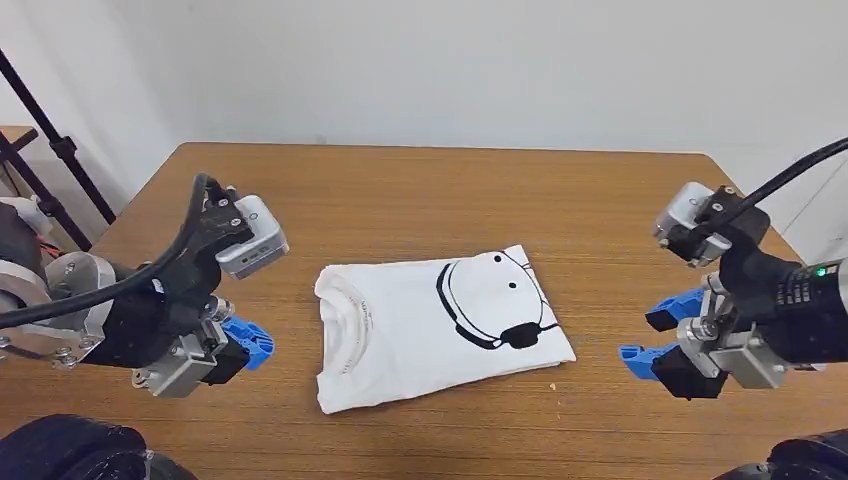}}
   \caption{The bimanual robot (left) and the T-shirt-folding task at its start and end (right two).}
   \label{fig:robot-setup}
   \end{figure}

\textbf{Robot and policy.}
The robot has two 7-DoF arms with custom grippers and folds a crumpled T-shirt on a table (Fig.~\ref{fig:robot-setup}).
Our policy is a flow-matching VLA trained on several hundred hours of private T-shirt-folding data.
It outputs 16-dimensional joint-position actions, and all jerks on this task exclude the two gripper dimensions, whose open and close steps would dominate them.
Chunks have $H=30$ actions at 30\,Hz, and the robot requests a new chunk every $s=15$ steps.
The inference latency, measured with the Jacobian-free methods, is about 73\,ms, which gives $d=2$.
RTC is slower: its policy computation for one chunk takes 112\,ms against their 44--45\,ms on an RTX 5090.
We still use $d=2$ for every method, which favors RTC.

\textbf{Offline tuning.}
We tune each method offline with two objectives, offline jerk for smoothness and nearest-chunk distance in place of success, which is hard to evaluate offline.
We run the guided policy along 34 recorded episodes, with about 500 trials per method, and hold out 9 other episodes for validation.
We search frozen length in $[0, 6]$, decay range in $[1, 13]$ ($13=H-s-d$), decay power in $[0.3, 16]$, and strengths from half to twice their defaults ($\beta$ in $[2.5, 10]$ and $\alpha$ in $[5, 20]$).
For convex blending, $\beta$ in $[0.5, 2]$ keeps the gate at $g=1$, because $c(t) \ge 2$.
Offline jerk is the jerk of the stream stitched from the guided chunks, relative to the unguided stream.
Nearest-chunk distance is the RMS distance between the guided chunk and the closest of several unguided chunks sampled from the same observation.
It thus measures how far guidance departs from what the policy would do without guidance.
We take the closest sample rather than the mean over samples so that a chunk following one mode of the multimodal policy is not penalized for its distance to the others.
In Kinetix, among 20 random settings, a lower nearest-chunk distance predicted higher success within each method (Spearman $-0.73$ to $-0.95$) and shorter episodes ($+0.56$ to $+0.83$). %

\begin{figure}[t]
\centering
\includegraphics[width=\columnwidth]{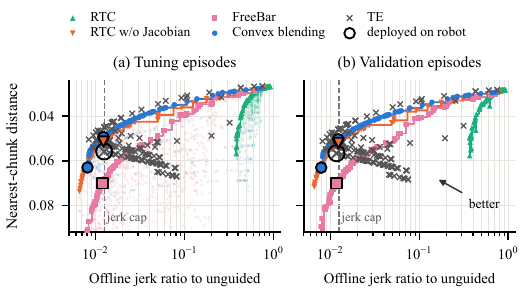}
\figcapskip
\caption{Offline Pareto fronts on the robot task, on (a) tuning and (b) validation episodes: nearest-chunk distance against offline jerk relative to the unguided stream (log scale). The vertical line marks the jerk cap 0.0125, and crosses mark TE with the weights of convex blending's Pareto front. Markers with black edges and the ringed cross (TE) are the five conditions deployed on the robot (Table~\ref{tab:robot}); the capped points of convex blending and RTC w/o Jacobian nearly coincide.}
\label{fig:vla}
\end{figure}

\textbf{Offline Pareto fronts.}
Both findings hold in the offline Pareto fronts (Fig.~\ref{fig:vla}).
Tuning lowers RTC's offline jerk only from 0.65 (untuned) to 0.38, whereas RTC w/o Jacobian, which searches the same ranges, reaches 0.0066, close to FreeBar (0.0080) and convex blending (0.0081) (Finding 1).
Within each Jacobian-free method, lower jerk costs a larger nearest-chunk distance (Finding 2).
For example, convex blending's validation nearest-chunk distance grows from 0.029 at its least smooth Pareto point to 0.063 at its smoothest point.

\textbf{Deployed conditions.}
For each method, we deploy the point with the lowest nearest-chunk distance under a cap on offline jerk (capped point), and the cap is common to all methods.
We set the cap to 0.0125 after safety checks, in which we ran candidate points alone on the robot and rejected any that jumped severely at chunk boundaries or often hit the joint-speed limit.
No RTC point could be deployed: RTC's lowest offline jerk is about 30 times this cap, and untuned RTC failed our safety check.
We did not deploy the policy without guidance either, whose offline jerk (1 by definition) is 80 times the cap.
We thus deploy five conditions: the capped points of the three Jacobian-free methods, the smoothest convex blending point, and TE with the weights of the capped convex blending point.

\textbf{Protocol and metrics.}
Each of 7 blocks runs the five conditions once in random order (35 episodes), and a fold within 3 minutes counts as success.
On the robot, we report chunk jerk, the jerk of the stream stitched from the executed chunks.
We split it into chunk-boundary jerk (the three third differences that span a chunk switch) and within-chunk jerk (the rest).

\begin{figure}[t]
\centering
\includegraphics[width=\columnwidth]{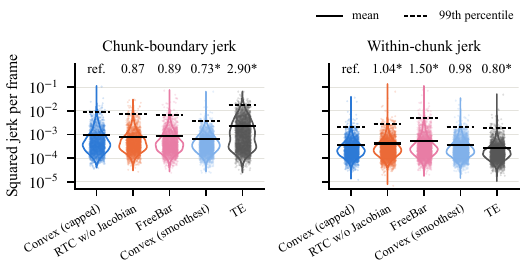}
\figcapskip
\caption{Chunk jerk per frame on the robot, split into chunk-boundary jerk (left; the third differences that span a chunk switch) and within-chunk jerk (right), with all frames of the 7 blocks pooled (log scale). Solid and dashed lines mark the mean and the 99th percentile. Numbers above the violins give the jerk relative to the capped convex blending point (median over blocks of the per-block ratio); $^{*}$ marks $p<0.05$ (paired Wilcoxon over 7 blocks, uncorrected).}
\label{fig:robot-jerk}
\end{figure}

\textbf{Results on the real robot.}
The robot results agree with both findings: no tuned RTC point could be deployed (Finding 1), and making convex blending smoother cost completion time, though not success (Finding 2).
The smoothest convex blending point had lower chunk-boundary jerk than the capped convex blending point, and about the same within-chunk jerk (Fig.~\ref{fig:robot-jerk}).
It succeeded in all 7 blocks but was slower in every block, by about 20\,s on average (Table~\ref{tab:robot}).

\textbf{Jacobian-free methods at the cap.}
At the cap, FreeBar showed no advantage over the two simpler Jacobian-free methods (Table~\ref{tab:robot}).
All three succeeded in 7 of 7 blocks, and their completion times did not differ significantly ($p \ge 0.16$, paired Wilcoxon over 7 blocks).
FreeBar was not smoother either: its within-chunk jerk was higher than that of the capped convex blending point (Fig.~\ref{fig:robot-jerk}).
Across the conditions with the same offline jerk, including TE, jerk on the robot differed by up to 2.9$\times$.
Offline jerk thus compares methods only roughly, but these gaps are far below RTC's 30-fold excess over the cap.

\begin{table}[t]
\centering
\caption{Robot results over 7 blocks. TE's time includes its four failed episodes, which were stopped at 52--86\,s.
}
\label{tab:robot}
\footnotesize
\setlength{\tabcolsep}{3pt}
\begin{tabular}{@{}lccc@{}}
\toprule
Condition & Off. jerk (val) & Succ. & Time [s] mean (med.) \\
\midrule
Convex (capped) & 0.012 & 7/7 & 46.1 (44.3) \\
RTC w/o Jacobian & 0.012 & 7/7 & 57.6 (53.2) \\
FreeBar & 0.012 & 7/7 & 57.4 (50.2) \\
Convex (smoothest) & 0.008 & 7/7 & 66.4 (61.2) \\
TE & 0.012 & 3/7 & 75.7 (68.1) \\
\bottomrule
\end{tabular}
\end{table}

\textbf{TE on the robot.}
TE often oscillated on the robot, although it had the same weights and offline jerk as the capped convex blending point.
It succeeded in 3 of 7 blocks, and all four failures were oscillations, as the RTC paper reported under injected delay~\citep{rtc}.
Compared with the capped convex blending point, its chunk-boundary jerk was much higher and its within-chunk jerk was lower (Fig.~\ref{fig:robot-jerk}).

\section{Conclusion}
\label{sec:conclusion}

We tuned four inference-time guidance methods for success and smoothness jointly and found that the Jacobian term keeps RTC from becoming smooth, in Kinetix and on the real-robot task (Figs.~\ref{fig:kinetix} and~\ref{fig:vla}); the Jacobian shrinks the correction in directions where the policy is confident (Fig.~\ref{fig:spectrum}).
Once smoothness is constrained, FreeBar does no better than the simpler Jacobian-free methods (Fig.~\ref{fig:kinetix} and Table~\ref{tab:robot}), and in Kinetix only convex blending reaches the smoothest region.

Guidance methods aim at smooth motion, yet they have mostly been tuned for task success.
Neither of our findings would be visible under success-only comparison.
We therefore encourage the community to take the success--smoothness trade-off into account when developing and evaluating guidance methods, and we hope that our tuning framework and the convex blending baseline will be useful for doing so.

\bibliographystyle{plainnat}
\bibliography{references}

\end{document}